\documentclass{article}

\usepackage[preprint,nonatbib]{unireps_2026}

\usepackage[utf8]{inputenc} 
\usepackage[T1]{fontenc}    
\usepackage{hyperref}       
\usepackage{url}            
\usepackage{booktabs}       
\usepackage{amsfonts}       
\usepackage{nicefrac}       
\usepackage{microtype}      
\usepackage{xcolor}         
\usepackage{graphicx} 
\usepackage{amsmath}
\usepackage{amssymb}
\usepackage{hyperref}
\usepackage{subcaption}

\usepackage[
  backend=biber,
  style=numeric, 
  sorting=none,
doi=false,
  url=false,
  isbn=false,
  eprint=true,
  giveninits=true,     
  maxbibnames=99,     
]{biblatex}

\DeclareFieldFormat{titlecase}{%
  \ifboolexpr{test {\ifcurrentfield{title}} and not test {\ifentrytype{book}}}
    {\MakeSentenceCase*{#1}}{#1}}

\DeclareSourcemap{
  \maps[datatype=bibtex]{
    \map{
      \step[fieldset=issn, null]
      \step[fieldset=note, null]
      \step[fieldset=month, null]
      \step[fieldset=language, null]
      \step[fieldset=abstract, null]
      \step[fieldset=keywords, null]
      \step[fieldset=urldate, null]
    }
    \map{
      \pertype{article}
      \pertype{inproceedings}
      \step[fieldset=publisher, null]
      \step[fieldset=editor, null]
      \step[fieldset=address, null]
      \step[fieldset=location, null]
    }
    \map{
      \pertype{inproceedings}
      \step[fieldset=pages, null]
      \step[fieldset=volume, null]
    }
  }
}
\title{Critical Period Order Shapes Representational Learning in Connected Sensory Pathways}

\author{%
  Jonathan Kubik  \\
  Interdisciplinary Transformation University\\
  Linz, Austria \\
  \texttt{jonathan.kubik@it-u.at} \\
  \And 
   Devon Jarvis  \\
 University of the Witwatersrand\\
  Johannesburg, South Africa \\
  \texttt{devon.jarvis@wits.ac.za} \\
  \And 
   Jie Mei  \\
  Interdisciplinary Transformation University\\
  Linz, Austria \\
  \texttt{jie.mei@it-u.at}
}

\begin{document}

\maketitle

\vspace{-0.3cm}
\begin{abstract}
  During development, the primary somatosensory, auditory and visual cortices undergo critical periods of heightened plasticity, during which they are strongly shaped by sensory experience. Strikingly, the order in which different sensory cortices mature is conserved across a wide range of species. Using artificial neural networks with predictive local learning rules, we show that feedforward connections between sensory areas can cause destructive interference, which is mitigated if the area with less salient input learns first. When learning rate schedules are evolved to optimize performance, a similar ordering arises in successful learners, suggesting the critical period order observed in biology may serve to protect each area's representation of its own modality.
\end{abstract}

\vspace{-0.5cm}
\section{Introduction}
\looseness=-1
Critical periods, which are periods of elevated plasticity during early development, are ubiquitous across species ranging from rodents to primates and humans~\cite{rehCriticalPeriodRegulation2020, knudsenSensitivePeriodsDevelopment2004}. Any defect during these periods, such as the absence or disruption of normal sensory inputs, can have lasting negative effects on sensory perception and consequently, behavior. A classic example is monocular deprivation in cats~\cite{SINGLECELLRESPONSESSTRIATE}, where suturing one eye shut during the critical period, but not after, renders the animal functionally blind in the sutured eye~\cite{dewsConsequencesMonocularDeprivation1970}. Perhaps even more striking is the conserved ordering of critical periods across modalities and species; somatosensory learning consistently comes first, followed by auditory and lastly by visual learning~\cite{rehCriticalPeriodRegulation2020, gottlieb1971}. This ordering cannot be explained solely by differences in how fast each sense organ matures. For instance, the separation in time between the primary auditory cortex (A1) and the primary visual cortex (V1) is dynamically enforced. Premature eye opening, and thus premature onset of V1's critical period, leads to premature closing of A1's critical period. On the other hand, if the critical period of V1 is delayed, the critical period of A1 also remains open for longer~\cite{moweryOnsetVisualExperience2016}. 

\looseness=-1
Artificial neural networks (ANNs), while not exhibiting the same plasticity windows as the brain, do still exhibit periods early in training during which deficits can induce irrecoverable damage to their performance~\cite{achilleCRITICALLEARNINGPERIODS2019}. This is also the case for multi-sensory integration, where initial defects prevent synergistic representations from emerging~\cite{kleinmanCriticalLearningPeriods2023a}, or lead to areas that are unable to be trained~\cite{kleinmanCriticalLearningPeriods2023}. 
While previous work has shown the existence of critical period-like stages in ANNs, in this study, we specifically investigate why a sequential ordering of periods of heightened plasticity may occur in neural networks with separate sensory pathways, and how brain-inspired inter-areal connectivity may lead to a natural preference for ordering of critical periods. 

Another form of critical period ordering is hierarchical staggering. Unlike the ordering of early critical periods seen in the primary sensory cortices, it follows a depthwise progression, where early sensory areas such as A1 and V1 mature first, while areas higher in the processing hierarchy, such as the association cortices, only mature once their upstream areas have matured~\cite{larsenCriticalPeriodPlasticity2023, sydnorInvestigatingHierarchicalCritical2026}. Here we show both an ordering effect in early parallel critical periods and confirm results from previous studies~\cite{delrocqSequentialCriticalPeriods, croitoruLearningRateCurriculum2025} about the performance benefits of hierarchical staggering. 

\begin{figure}[htp!]
    \centering
    \includegraphics[width=1\linewidth]{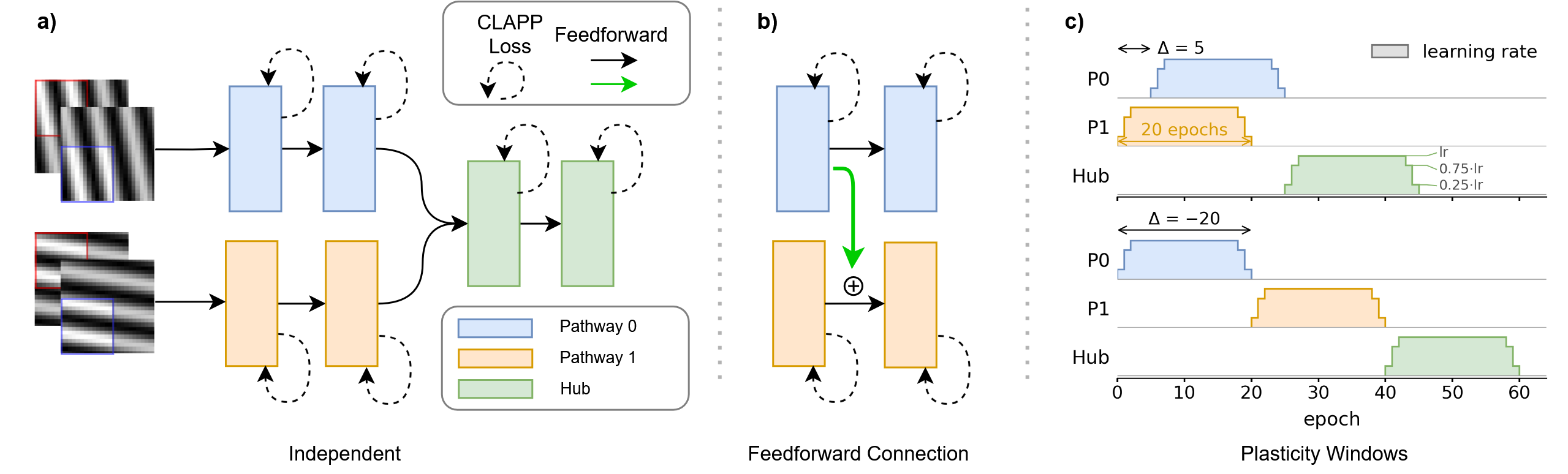}
    \caption{Our model and the ordering of plasticity windows. \textbf{a)} Each pathway receives patches of independent grating patterns. We pre-train each layer of the pathways and the hub using the CLAPP objective, which is a contrastive layerwise-local learning rule~\cite{illingLocalPlasticityRules}. \textbf{b)} Feedforward connection between the connected pathways. The second layer of the receiver (Pathway 1, orange) takes as input the sum of its first layer output and the sender’s (Pathway 0, blue) first layer output. \textbf{c)} Each pathway and the hub has a plasticity window of 20 epochs. We test ordering effects by sliding one pathway's window forwards or backwards, with the hub's window always starting immediately once both pathways have finished.}
    \label{fig:model}
         \begin{subfigure}{0.1\linewidth}
        \phantomcaption
        \label{fig:model-a}
    \end{subfigure}
         \begin{subfigure}{0.48\linewidth}
        \phantomcaption
        \label{fig:model-b}
    \end{subfigure}
    \begin{subfigure}{0.1\linewidth}
        \phantomcaption
        \label{fig:model-c}
    \end{subfigure}
        \vspace{-0.15cm}
\end{figure}

\section{Methods}
\looseness=-1
To investigate why critical periods may be ordered for different sensory cortices, we created a toy model with two separate pathways and respective inputs, which both feed into a hub module (Fig.~\ref{fig:model-a}). We refer to the pathways as Pathway 0 and Pathway 1, and their corresponding layers as Layer 0 and Layer 1. Motivated by anatomical evidence that the primary somatosensory cortex (S1), A1 and V1 are directly interconnected~\cite{Henschke2014, henschke_2018}, we implemented inter-areal feedforward connections in our model (Fig.~\ref{fig:model-b}), with the aim of measuring the impact of connectivity on ordering effects. We define the origin of the feedforward connection as the sender, and the target as the receiver. In the uni-directional case, Pathway 0 will always be the sender and Pathway 1 the receiver. In a bi-directional connection, each pathway acts as both a sender and a receiver. Each layer in a pathway has a layer-wise local predictive self-supervised learning objective, specifically, the CLAPP objective as in Illing et al.~\cite{illingLocalPlasticityRules}. Predictive learning rules are a common hypothesis about how cortical areas learn~\cite{bakhtiariFunctionalSpecializationVisual2021, kellerPredictiveProcessingCanonical2018} and previous work suggests local learning rules may be necessary for certain types of critical periods~\cite{delrocqSequentialCriticalPeriods}.

We then generated synthetic data in the form of visual gratings with random phase and orientation, as they provide natural targets for the CLAPP objective. To simulate different input modalities, each pathway receives its own independent $24 \times 24$ grating  (Fig.~\ref{fig:model-a}). Gratings are tiled to create overlapping patches of size $16\times 16$, with the first row patches being the anchors and the second row patches the targets of the contrastive loss. Each layer of a pathway is a convolutional layer with 64 channels, while the hub layers have 128 channels. As a downstream task, we defined a binary classification problem with class 0 if $\left(\theta_0 + \theta_1\right) \bmod 180^\circ \in [0^\circ, 90^\circ) $ and class 1 otherwise, where $\theta_P \in [0^\circ, 180^\circ)$ is the orientation of the grating in pathway $P$. The task is solved via a linear probe on the frozen pre-trained model. Although each orientation is linearly decodable even from a randomly initialized network, a linear probe on such a network performs no better than at chance on the classification task. This task formulation hence allowed us to measure the impact of learned versus random features.

We additionally defined 20-epoch long windows of plasticity for each pathway and the hub. The learning rates of the windows were chosen for optimal performance on the downstream task with the independent topology (see Appendix~\ref{sec:training} for details and reasoning behind model choices). We slid the plasticity window of one pathway in both directions (Fig.~\ref{fig:model-c}), thereby varying the ordering of the pathways and measured the impact of window distance on downstream performance. The hub's plasticity window always occurred after the pathways' windows. This was to assess if the ordering of the connected pathways has a permanent effect on downstream performance, regardless of their relative timing to the hub's. 

To better quantify the impact of ordered plasticity windows on the pathways, we additionally measured the explained variance for each input in a pathway's representation (see Appendix~\ref{sec:variance}). This allowed us to investigate whether one pathway encodes more information from its own input or from a connected pathway. To amplify possible ordering effects, we further created an imbalance in input saliency between modalities by varying the contrast of Pathway 1's grating and conducted a grid-search on different learning orderings and contrast asymmetries (see Appendix~\ref{sec:training}). 

Lastly, to check whether any ordering effects would naturally arise when optimizing the learning rates more flexibly, we meta-learned learning rate curves for each pathway and the hub. We parametrized each curve via four control points of a spline function and used the corresponding learning rate at each epoch. The control points were optimized using CMA-ES~\cite{hansenCompletelyDerandomizedSelfadaptation2001, hansenCMAEvolutionStrategy2023}, using downstream performance as a fitness signal (see Appendix~\ref{sec:meta-learning}). No ordering was enforced a priori; all areas were trained for 40 epochs simultaneously with meta-learned learning rates. Instead of searching through multiple contrast levels, we only lowered Pathway 1's (the receiver's) contrast to 0.7. We conducted ten meta-learning trials, each with different random seeds.

\begin{figure}[htp!]
    \centering
    \includegraphics[width=1\linewidth]{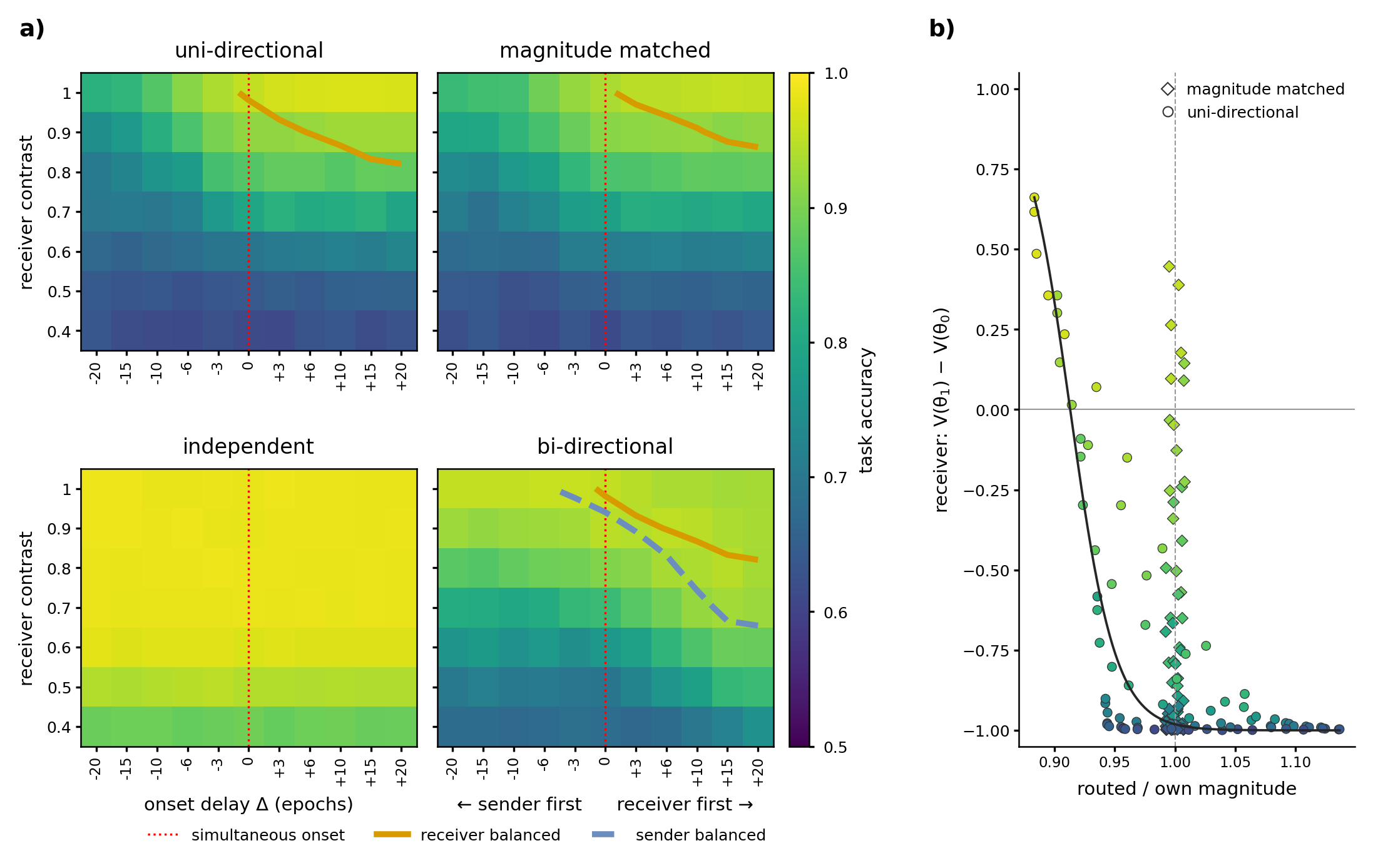}
    \caption{Ordering effects in coupled pathways.\ \textbf{a)} Heatmaps of average downstream accuracies averaged over 10 random seeds at different learning orderings and input difficulties. We plot the relative timing of learning (x axis) against the input contrast of the receiver (y axis). The onset delay $\Delta$ is the delay of the sender's plasticity window with respect to the receiver's. In the bi-directional case, where two senders exist, the delay is of the sender with constant contrast. The orange and blue contour lines signify when both inputs explain the variance of the pathway's representation equally well. They can hence be seen as phase transitions where one input modality becomes more dominant than the other.\ 
  \textbf{b)} Explained variance ($V$) of the receiver's representation, with 1 meaning all the variance is explained by its own input $\theta_1$, and -1 meaning the sender's input $\theta_0$ explains all of the variance. Points are colored according to accuracy. On the x axis, we show the ratio of the receiver's routed to its own layer 0 output magnitude at the start of its own plasticity window.  Diamonds are runs where the magnitudes were normalized to be equal. The black line is a fitted sigmoid.}
    \label{fig:softer_heatmap}
     \begin{subfigure}{0.48\linewidth}
        \phantomcaption
        \label{fig:figure-a}
    \end{subfigure}
    \begin{subfigure}{0.48\linewidth}
        \phantomcaption
        \label{fig:figure-b}
    \end{subfigure}
        \vspace{-0.15cm}
\end{figure}
\begin{figure}[htp!]
    \centering
    \includegraphics[width=1\linewidth]{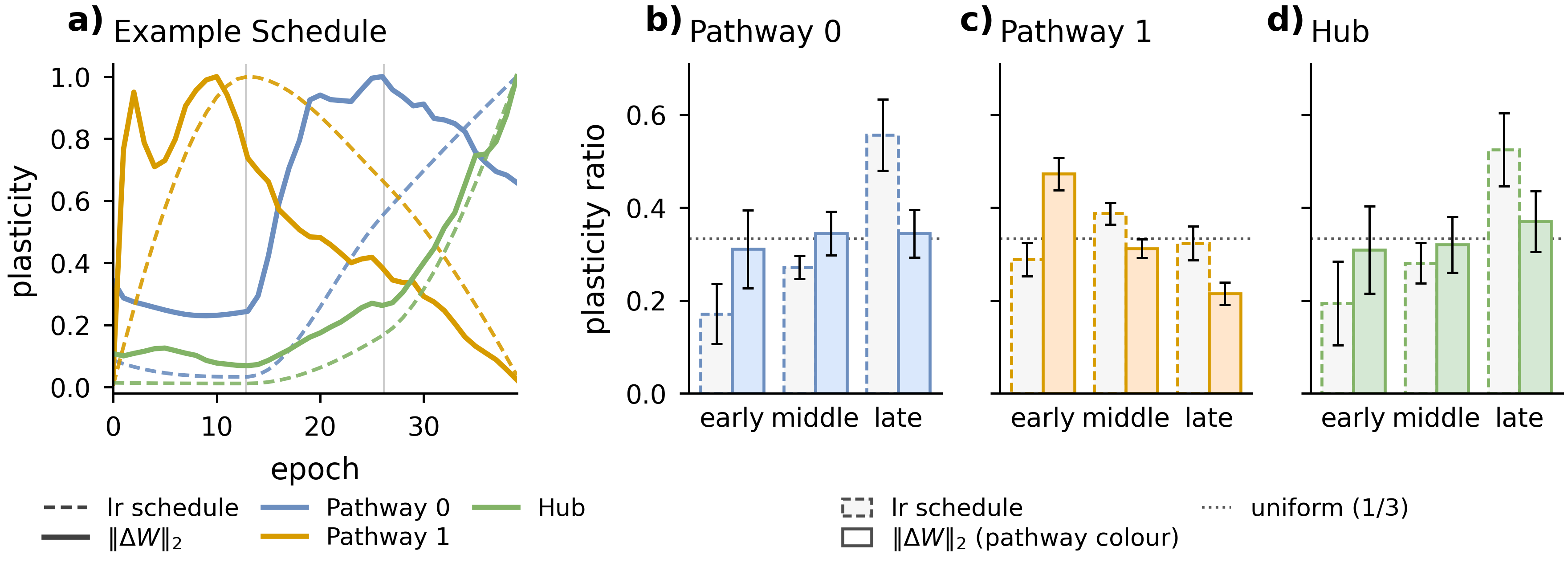}
    \caption{Meta-learning results for the uni-directional topology (Fig.~\ref{fig:figure-a}).\ \textbf{a)} An example of a learning rate schedule found by the meta-learner, and the associated parameter update magnitudes (both peak-normalized).\ \textbf{b)}, \textbf{c)} and \textbf{d)} Learning rate schedules and mean parameter update magnitudes of all ten meta-learning runs, divided into early, middle and late phases. The parameter magnitudes were averaged over 20 random seeds for each curve. Error bars: the standard error of the mean (SEM). }
  
    \label{fig:plasticity_masses}
    \begin{subfigure}{0.1\linewidth}
        \phantomcaption
        \label{fig:meta-a}
    \end{subfigure}
         \begin{subfigure}{0.48\linewidth}
        \phantomcaption
        \label{fig:meta-b}
    \end{subfigure}
    \begin{subfigure}{0.1\linewidth}
        \phantomcaption
        \label{fig:meta-c}
    \end{subfigure}
        \begin{subfigure}{0.1\linewidth}
        \phantomcaption
        \label{fig:meta-d}
    \end{subfigure}
    \vspace{-0.15cm}
\end{figure}

\section{Results}
\looseness=-1
Independent pathways exhibit no ordering effect. For connected pathways, our results show a clear input-saliency dependence (Fig.~\ref{fig:softer_heatmap}). In the uni-directional case, we observe an ordering preference that grows stronger as the input saliency between pathways becomes more asymmetric. In general, the lower the receiver's contrast, the longer it needs to learn before the sender to have both good performance and balanced representations. A strong reversed ordering has a clear negative effect, with a higher impact at lower contrast (Fig.~\ref{fig:figure-a}). For the bi-directional setup, where both pathways receive reciprocal feedforward connections, we see a similar ordering effect which scales with input saliency, where an ordering is necessary to ensure the inputs are equally well represented. 

Measuring the explained variance ($V$) of the receiver's representations demonstrates that certain orderings lead to a collapse of its own input modality, instead predominantly encoding only the modality from the coupled pathway (Fig.~\ref{fig:figure-b}). In Fig.~\ref{fig:figure-a}, we highlight where the explained variance is equal for both inputs. Together, these show that a pathway with less salient input needs a longer head start to be able to represent its own and the coupled input at least equally well, with even longer separations needed if the less salient area should predominantly encode its own input, as is presumably the case in the brain.

We also observe a magnitude effect (Fig.~\ref{fig:figure-b}): The higher the routed magnitude is compared to the receiver's own Layer 0 output, the more performance drops. However, even after both pathways' Layer 0 outputs were normalized to be of equal magnitude (Fig.~\ref{fig:figure-a} magnitude-matched plot and diamonds in Fig.~\ref{fig:figure-b}), the ordering effect still appeared, confirming that while the magnitude difference correlated with performance, it was not the sole cause.
\looseness=-1

 When we use the same topologies in our meta-learning setup, the evolved learning rate curves result in a similar ordering of pathway plasticity (see Fig.~\ref{fig:plasticity_masses}). However, not all meta-learners converged to successful solutions. The ones that were unsuccessful did not exhibit ordering effects (see Appendix~\ref{sec:meta-learning}). Note that the learning rate schedules alone would lead to a different conclusion, however the measured plasticity supports the ordering. In the sliding window experiment, ordered windows lead to ordered measured plasticity as well~(Fig.~\ref{fig:window_plasticity} in Appendix). In addition to an ordering between connected pathways, hierarchical staggering consistently emerges in all successful meta-learned curves as well (Fig.~\ref{fig:meta-d}), confirming previous results~\cite{delrocqSequentialCriticalPeriods, croitoruLearningRateCurriculum2025} that hierarchical critical periods can improve performance.

\newpage

\section{Discussion}
\looseness=-1
Our results indicate that a possible reason for the ordering of critical periods in sensory cortices may lie in the area-level connectivity. Consistent with early ideas about competing modalities~\cite{Turkewitz1982_modality_competition}, we showed that a feedforward connection can prevent an area from properly learning representations of its own sensory modality, which is exacerbated when its own input is less salient. Mapping this to biology, it would imply that areas that are tightly coupled, such as S1 and V1~\cite{Henschke2014}, would have a preferred ordering if their inputs differ in saliency. Taking the same argument in reverse, it implies that the saliency of somatosensory inputs could be lower than that of visual inputs. In addition, our results provide a hint as to why the connections from A1 to V1 are predominantly \textit{feedback} and not \textit{feedforward}~\cite{Henschke2014}: A strong feedforward connection may lead to V1 learning from A1 instead of properly processing its own inputs. What is unclear is whether biology constrains its maturation ordering due to the topology, or whether the topology is constrained due to ordering, or both. It seems likely, however, that biology is biased towards certain topologies, as early interactions between S1, A1 and V1 have been shown, for example, to improve reaction times in animals and humans~\cite{sperdin_audio_somatosensory_rt_2009, Gleiss2012_audio_visual_benefit_2012, Henschke2014}. Our model does not exhibit any benefit for such connections; it only highlights their potential dangers. 

In future research, we aim to extend our model with more biologically faithful topologies, such as connectivity patterns and strengths matched to data about inter-cortical connections and cross-modal thalamic input connections, including connectivity derived from connectomes. Another possible extension is using more realistic modality differences instead of grating contrasts. 

\begin{ack}
We would like to thank Christoph Miehl, Daniel Klotz and Guillaume Bellec for helpful discussions and feedback.
\end{ack}

\printbibliography

@article{Henschke2014,
  title = {Possible anatomical pathways for short-latency multisensory integration processes in primary sensory cortices},
  volume = {220},
  DOI = {10.1007/s00429-013-0694-4},
  number = {2},
  journal = {Brain Structure and Function},
  author = {Henschke,  Julia U. and Noesselt,  T\"{o}mme and Scheich,  Henning and Budinger,  Eike},
  year = {2015},
  pages = {955–977}
}

@misc{delrocqSequentialCriticalPeriods,
  title      = {Sequential critical periods support efficient local representation learning in a model of visual processing},
  author     = {Delrocq,  Ariane and Zihan,  Wu S. and Bellec,  Guillaume and Gerstner,  Wulfram},
  eprint     = {10.1101/2024.12.20.629674},
  eprinttype = {bioRxiv},
  year       = {2026}
}

@article{henschke_2018,
  title = {Crossmodal Connections of Primary Sensory Cortices Largely Vanish during Normal Aging},
  author = {Henschke, Julia U. and Ohl, Frank W. and Budinger, Eike},
  year = 2018,
  journal = {Frontiers in Aging Neuroscience},
  volume = {10},
  eid = {52},
  doi = {10.3389/fnagi.2018.00052},
}

@article{knudsenSensitivePeriodsDevelopment2004,
  title={Sensitive periods in the development of the brain and behavior},
  author={Knudsen, Eric I},
  journal={Journal of Cognitive Neuroscience},
  volume={16},
  number={8},
  pages={1412--1425},
  year={2004},
}

@article{rehCriticalPeriodRegulation2020,
author = {Rebecca K. Reh  and Brian G. Dias  and Nelson III, Charles A.  and Daniela Kaufer  and Janet F. Werker  and Bryan Kolb  and Joel D. Levine  and Takao K. Hensch },
title = {Critical period regulation across multiple timescales},
journal = {Proceedings of the National Academy of Sciences},
volume = {117},
number = {38},
pages = {23242--23251},
year = {2020},
doi = {10.1073/pnas.1820836117},
}

@article{SINGLECELLRESPONSESSTRIATE,
  title={Single-cell responses in striate cortex of kittens deprived of vision in one eye},
  author={Wiesel, Torsten N and Hubel, David H},
  journal={Journal of Neurophysiology},
  volume={26},
  number={6},
  pages={1003--1017},
  year={1963}
}

@article{dewsConsequencesMonocularDeprivation1970,
  title = {Consequences of monocular deprivation on visual behaviour in kittens},
  volume = {206},
  ISSN = {1469-7793},
  DOI = {10.1113/jphysiol.1970.sp009023},
  number = {2},
  journal = {The Journal of Physiology},
  author = {Dews,  P. B. and Wiesel,  T. N.},
  year = {1970},
  month = Feb,
  pages = {437–455}
}

@article{moweryOnsetVisualExperience2016,
  title   = {The onset of visual experience gates auditory cortex critical periods},
  author  = {Mowery, Todd M. and Kotak, Vibhakar C. and Sanes, Dan H.},
  journal = {Nature Communications},
  volume  = {7},
  eid   = {10416},
  year    = {2016}
}

@inproceedings{
achilleCRITICALLEARNINGPERIODS2019,
title={Critical Learning Periods in Deep Networks},
author={Alessandro Achille and Matteo Rovere and Stefano Soatto},
booktitle={International Conference on Learning Representations},
year={2019},
}

@inproceedings{kleinmanCriticalLearningPeriods2023a,
  title     = {Critical learning periods for multisensory integration in deep networks},
  author    = {Kleinman, Michael and Achille, Alessandro and Soatto, Stefano},
  booktitle = {Proceedings of the IEEE/CVF Conference on Computer Vision and Pattern Recognition},
  pages     = {24296--24305},
  year      = {2023}
}

@inproceedings{kleinmanCriticalLearningPeriods2023,
  title     = {Critical learning periods emerge even in deep linear networks},
  author    = {Kleinman, Michael and Achille, Alessandro and Soatto, Stefano},
  booktitle = {International Conference on Learning Representations},
  year      = {2024}
}

@article{sydnorInvestigatingHierarchicalCritical2026,
  title = {Investigating Hierarchical Critical Periods in Human Neurodevelopment},
  author = {Sydnor, Valerie J. and Ojha, Amar and Larsen, Bart and Martinez, Angela and Calabro, Finnegan J. and Luna, Beatriz},
  year = 2026,
  month = jan,
  journal = {Neuropsychopharmacology},
  volume = {51},
  number = {1},
  pages = {67--85},
  issn = {1740-634X},
  doi = {10.1038/s41386-025-02246-5},
}

@article{larsenCriticalPeriodPlasticity2023,
  title = {A critical period plasticity framework for the sensorimotor–association axis of cortical neurodevelopment},
  volume = {46},
  ISSN = {0166-2236},
  url = {http://dx.doi.org/10.1016/j.tins.2023.07.007},
  DOI = {10.1016/j.tins.2023.07.007},
  number = {10},
  journal = {Trends in Neurosciences},
  publisher = {Elsevier BV},
  author = {Larsen,  Bart and Sydnor,  Valerie J. and Keller,  Arielle S. and Yeo,  B.T. Thomas and Satterthwaite,  Theodore D.},
  year = {2023},
  month = Oct,
  pages = {847–862}
}

@incollection{gottlieb1971,
  author    = {Gottlieb, Gilbert},
  title     = {Ontogenesis of sensory function in birds and mammals},
  booktitle = {The Biopsychology of Development},
  editor    = {Tobach, Ethel and Aronson, Lester R. and Shaw, Evelyn},
  publisher = {Academic Press},
  address   = {New York},
  year      = {1971},
  pages     = {67--128}
}

@article{sperdin_audio_somatosensory_rt_2009,
  title = {Early, Low-Level Auditory-Somatosensory Multisensory Interactions Impact Reaction Time Speed},
  author = {Sperdin, Holger F. and Cappe, C{\'e}line and Foxe, John J. and Murray, Micah M.},
  year = 2009,
  journal = {Frontiers in Integrative Neuroscience},
  volume = {3},
  eid = {2},
  issn = {1662-5145},
  doi = {10.3389/neuro.07.002.2009},
}

@article{Gleiss2012_audio_visual_benefit_2012,
  title = {Audio-Visual Detection Benefits in the Rat},
  volume = {7},
  ISSN = {1932-6203},
  url = {http://dx.doi.org/10.1371/journal.pone.0045677},
  DOI = {10.1371/journal.pone.0045677},
  number = {9},
  journal = {PLoS ONE},
  publisher = {Public Library of Science (PLoS)},
  author = {Gleiss,  Stephanie and Kayser,  Christoph},
  editor = {Boraud,  Thomas},
  year = {2012},
  month = Sept,
  eid = {e45677}
}

@article{Turkewitz1982_modality_competition,
  title = {Limitations on input as a basis for neural organization and perceptual development: A preliminary theoretical statement},
  volume = {15},
  ISSN = {1098-2302},
  url = {http://dx.doi.org/10.1002/dev.420150408},
  DOI = {10.1002/dev.420150408},
  number = {4},
  journal = {Developmental Psychobiology},
  publisher = {Wiley},
  author = {Turkewitz,  Gerald and Kenny,  Patricia A.},
  year = {1982},
  month = July,
  pages = {357–368}
}

@article{croitoruLearningRateCurriculum2025,
  title={Learning rate curriculum},
  author={Croitoru, Florinel-Alin and Ristea, Nicolae-C{\u{a}}t{\u{a}}lin and Ionescu, Radu Tudor and Sebe, Nicu},
  journal={International Journal of Computer Vision},
  volume={133},
  number={1},
  pages={291--314},
  year={2025},
}

@inproceedings{illingLocalPlasticityRules,
 author = {Illing, Bernd and Ventura, Jean and Bellec, Guillaume and Gerstner, Wulfram},
 booktitle = {Advances in Neural Information Processing Systems},
 editor = {M. Ranzato and A. Beygelzimer and Y. Dauphin and P.S. Liang and J. Wortman Vaughan},
 pages = {30365--30379},
 publisher = {Curran Associates, Inc.},
 title = {Local plasticity rules can learn deep representations using self-supervised contrastive predictions},
 volume = {34},
 year = {2021}
}

@inproceedings{bakhtiariFunctionalSpecializationVisual2021,
 author = {Bakhtiari, Shahab and Mineault, Patrick and Lillicrap, Timothy and Pack, Christopher and Richards, Blake},
 booktitle = {Advances in Neural Information Processing Systems},
 editor = {M. Ranzato and A. Beygelzimer and Y. Dauphin and P.S. Liang and J. Wortman Vaughan},
 pages = {25164--25178},
 publisher = {Curran Associates, Inc.},
 title = {The functional specialization of visual cortex emerges from training parallel pathways with self-supervised predictive learning},
 url = {https://proceedings.neurips.cc/paper_files/paper/2021/file/d384dec9f5f7a64a36b5c8f03b8a6d92-Paper.pdf},
 volume = {34},
 year = {2021}
}

@article{kellerPredictiveProcessingCanonical2018,
  title = {Predictive Processing: A Canonical Cortical Computation},
  volume = {100},
  ISSN = {0896-6273},
  url = {http://dx.doi.org/10.1016/j.neuron.2018.10.003},
  DOI = {10.1016/j.neuron.2018.10.003},
  number = {2},
  journal = {Neuron},
  publisher = {Elsevier BV},
  author = {Keller,  Georg B. and Mrsic-Flogel,  Thomas D.},
  year = {2018},
  month = Oct,
  pages = {424–435}
}

@article{hansenCompletelyDerandomizedSelfadaptation2001,
  title = {Completely Derandomized Self-Adaptation in Evolution Strategies},
  volume = {9},
  ISSN = {1530-9304},
  url = {http://dx.doi.org/10.1162/106365601750190398},
  DOI = {10.1162/106365601750190398},
  number = {2},
  journal = {Evolutionary Computation},
  publisher = {MIT Press},
  author = {Hansen,  Nikolaus and Ostermeier,  Andreas},
  year = {2001},
  pages = {159–195}
}

@misc{hansenCMAEvolutionStrategy2023,
      title={The {CMA} Evolution Strategy: A Tutorial}, 
      author={Nikolaus Hansen},
      year={2023},
      eprint={1604.00772},
      archivePrefix={arXiv},
      primaryClass={cs.LG},
      url={https://arxiv.org/abs/1604.00772}, 
}

\appendix

\section{Appendix}

\subsection{Model}
\looseness=-1
Each layer is a torch.nn.Conv2d layer from PyTorch, with kernel size 3 and stride 1, with a zero padding of 1 to prevent a reduction in size. No batch or layer norms were used.
Each pathway has two layers with 64 channels, the hub module has two layers with 128 channels. 
The hub receives concatenated inputs from the pathways.
Coupled pathways have a feedforward connection between them. In the uni-directional case, Pathway 0 Layer 0 sums its output with Pathway 1 Layer 0, which is then fed into Pathway 1 Layer 1. For the bi-directional case this happens with Pathway 1 as the origin as well. Note that this setup was chosen such that we have inter-areal connections without introducing computational cycles. In other words, a single forward pass is sufficient regardless of topology. A more realistic model may use multiple recurrent neural networks as areas instead, with time-delayed inter-areal connections.

\subsection{Synthetic data and Pre-Training}
\looseness=-1
\label{sec:training}
Each pre-training run receives 2000 data samples of two $24 \times 24$ gratings, one for each pathway. Each grating is drawn with a random orientation and phase (grating offset), with 4 cycles across the 24-pixel image. The gratings are then split into four overlapping patches of size $16 \times 16$. The patches of the first row are used as anchors, the second row as contrastive targets. Targets from other samples are used as negatives. 
To simulate salience or difficulty of a modality we vary the contrasts of gratings, defined via the Michelson formula: $C = \frac{I_{\max} - I_{\min}}{I_{\max} + I_{\min}}$. A contrast of $C = 0.5$ would then have a maximum intensity of $I_{\max} = 0.75$ and a minimum intensity of $I_{\min} = 0.25$.

Each layer computes the Contrastive, Local and Predictive Plasticity (CLAPP) objective~\cite{illingLocalPlasticityRules}, which uses a hinge loss on a similarity score, $L = \max (0, 1 - \gamma s)$, where $s$ is the score and $\gamma \in \{-1, 1\}$ the direction of the loss, depending on the target being a positive or a contrastive target. Before computing the similarity score, we average the layer outputs spatially. I.e., we reduce $(C \times W \times H \rightarrow  C)$, with $C$ being channels and $H,W$ being height and width respectively. The similarity is an unnormalized dot-product (pure cosine similarity performed worse in our experiments, presumably due to the hinge loss). We use Adam with PyTorch default parameters and each layer has its gradient detached, to enforce layer-locality. This is also the case for feedforward connections between pathways; no gradients flow through these pathways. Adam is freshly initialized at the start of a window, to prevent it from accumulating gradients before the window starts.

\begin{figure}
    \centering
    \includegraphics[width=0.9\linewidth]{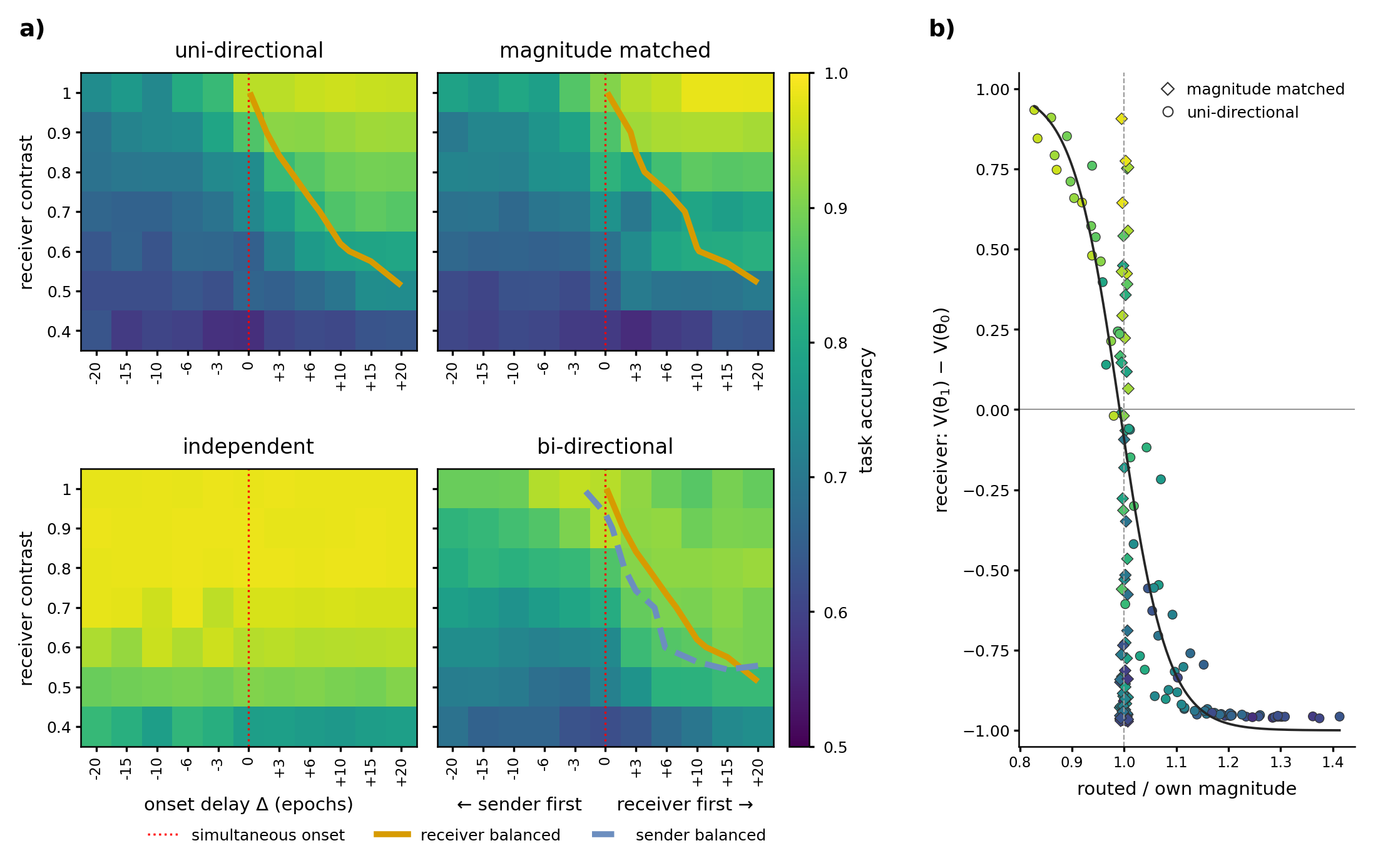}
    \caption{Similar to Figure~\ref{fig:softer_heatmap}, but with a higher learning rate, which makes lower contrasts more difficult and amplifies the impact of ordering.}
    \label{fig:heatmap}
\end{figure}

Learning rates were first optimized using a grid search with independent pathways and constant learning rates. 
For our experiments with symmetric contrasts, many learning rates were performing equally well. However, some learning rates experienced a faster degradation at lower contrasts, usually learning rates of higher magnitude. We chose for Figure~\ref{fig:softer_heatmap} the learning rates in a way to be optimal for different contrast levels for independent pathways, resulting in learning rates of 0.0006 for the pathways and 0.0003 for the hub. 
We also experimented with learning rates that, while solving the symmetric contrast case equally well, were impacted more strongly by contrast differences (Fig.~\ref{fig:heatmap}, $0.0411$ for the pathways and $0.0125$ for the hub).

 The minimum number of epochs needed for good performance was 12. The learning windows were then expanded to 20 to increase the range of possible separation. The windows have a slight on- and off-ramp to make the transition from and to zero plasticity less abrupt. At window onset, the first learning is 0.25 and the second 0.75 times the value of the top learning rate. At the off-ramp this is reversed. 

\subsection{Meta-Learning}
\looseness=-1
\label{sec:meta-learning}
We used CMA-ES~\cite{hansenCompletelyDerandomizedSelfadaptation2001, hansenCMAEvolutionStrategy2023} as our meta-learning algorithm, with four control points per pathway and the hub as the genome. We hence optimized a 12-dimensional real valued vector, which was fed into a sigmoid with a maximum of 0.01. Control points below $2 \times 10^{-5}$ were set to 0. The control points could hence take values in $\{0 \} \cup (0.00002, 0.01)$.
The spline used is a Piecewise Cubic Hermite Interpolating Polynomial (PCHIP) spline, chosen because it preserves monotonicity (unlike splines which might have values larger or lower than any of the control points). 
For the meta-learning approach we constrain the runs to a total of 40 epochs with the control points uniformly allocated. 

We fixed the contrasts to $1.0$ for Pathway 0 and $0.7$ for Pathway 1. Experiments were done both with independent and connected pathways, with independent pathways showing no consistent ordering and uni-directional pathways exhibiting the ordering effect shown in Fig.~\ref{fig:plasticity_masses}. For each topology we conducted ten separate meta-learning runs with different random initializations.
\looseness=-1
We trained for 40 generations, with $\mu = 5$ and $\lambda = 8$. We kept the two best performing candidates alive without mutation (i.e., two elites). The fitness function is simply the downstream accuracy.

\begin{figure}
    \centering
    \includegraphics[width=0.95\linewidth]{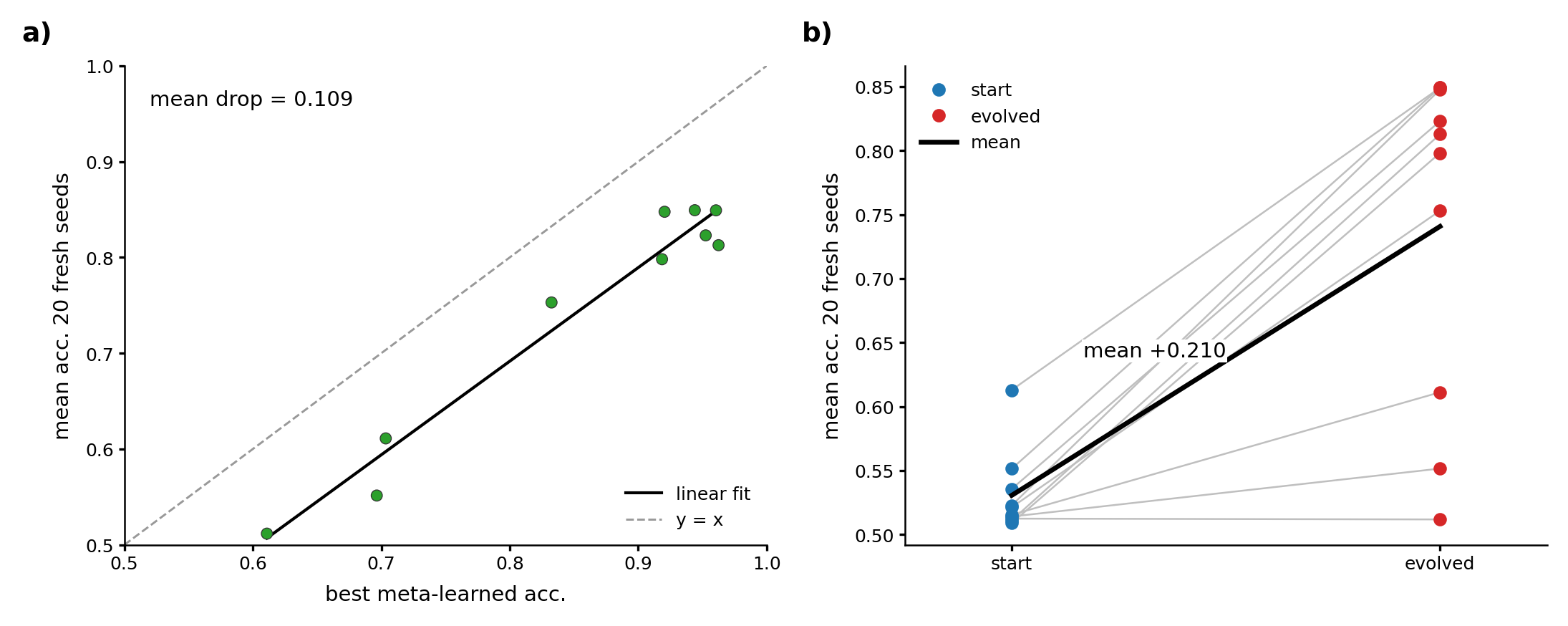}
    \caption{Meta-learning results. \textbf{a)} Meta-learned curves were re-tested with 20 new seeds and compared to the mean accuracy reported by the meta-learner, to test seed overfitting. We plot a linear fit to show correlation with true accuracy. \textbf{b)} Accuracies at the start of meta-learning versus at the end (evolved).}
    \label{fig:cmaes-seed-overfit}
             \begin{subfigure}{0.48\linewidth}
        \phantomcaption
        \label{fig:overfit-a}
    \end{subfigure}
    \begin{subfigure}{0.1\linewidth}
        \phantomcaption
        \label{fig:overfit-b}
    \end{subfigure}
\end{figure}

\begin{figure}
    \centering
    \includegraphics[width=1\linewidth]{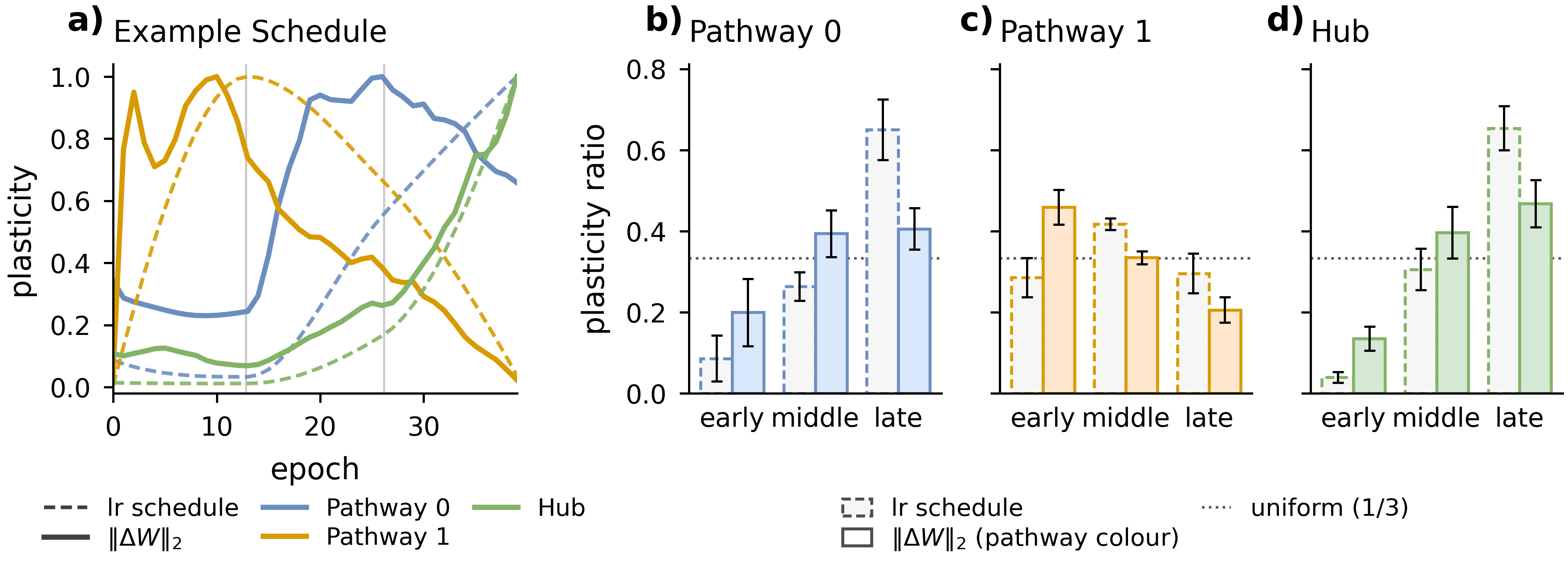}
    \caption{Similar to Fig.~\ref{fig:plasticity_masses} but dropping the three worst performing runs in Fig.~\ref{fig:cmaes-seed-overfit}, which leads to an even clearer ordering of pathways.}
    \label{fig:dropped_plasticity}
\end{figure}

\begin{figure}
    \centering
    \includegraphics[width=1\linewidth]{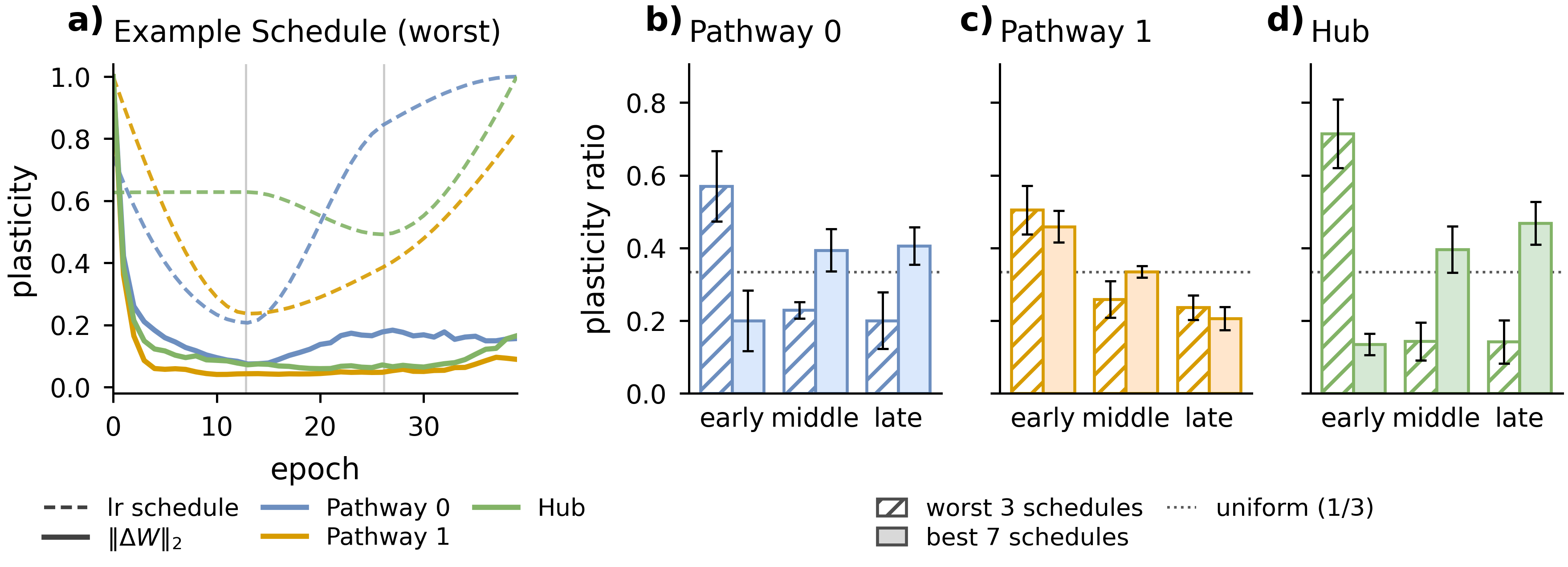}
    \caption{Comparing the three worst performing meta-learned schedules with the seven best performing.}
    \label{fig:worst_best}
\end{figure}

Each candidate vector was evaluated 5 times, to account for seed variance, with seeds changing every generation. Without the generational seed changes, the meta-learner overfit on the evaluation seeds. With generational seeds there was still a slight seed overfitting (Fig.~\ref{fig:cmaes-seed-overfit}, a mean drop of $0.116$ in accuracy when compared to 20 new seeds), but it never plateaued as without it (data not shown). Note that accuracies are generally lower due to the more difficult task setup. Randomly initialized learning rates are at chance-performance (Fig.~\ref{fig:overfit-b}). Three meta-learning runs also did not achieve a high performance, with one showing no improvement at all comared to its initialization (Fig.~\ref{fig:cmaes-seed-overfit}). If we exclude these three worst performing runs, we see that the plasticity of the successful runs shows an even clearer ordering of pathways~(Fig.~\ref{fig:dropped_plasticity}). In fact, a consistent problem with the three low performing runs was that they exhibited a reversed hierarchical staggering, with high plasticity for the hub at the beginning, and low plasticity later (see Fig.~\ref{fig:worst_best} for a comparison).

\begin{figure}
    \centering
    \includegraphics[width=0.95\linewidth]{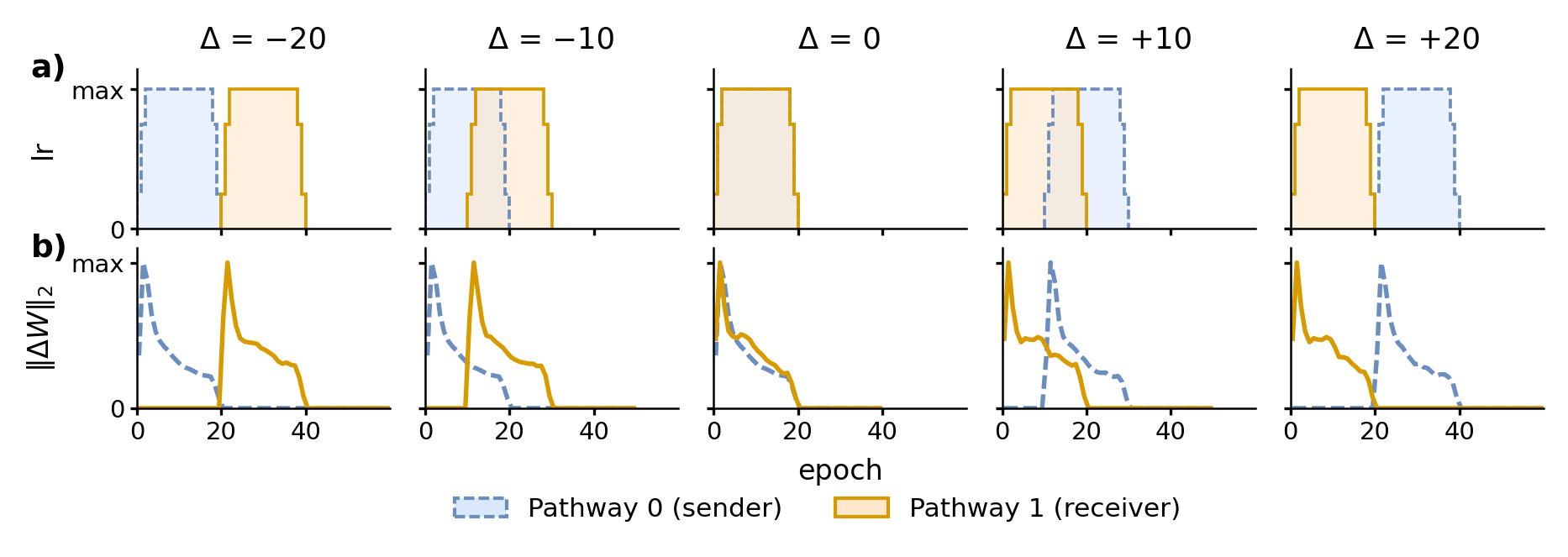}
    \caption{Window and plasticity ordering. \textbf{a)} Different orderings of the learning windows. \textbf{b)} The same ordering as for the windows appears in the parameter update magnitudes for a uni-directional topology.}
    \label{fig:window_plasticity}
\end{figure}

As seen in Fig.~\ref{fig:plasticity_masses}, the meta-learned learning rates themselves did not clearly support an ordering effect. Only when measuring parameter update magnitudes did a similar ordering effect to the sliding window appear. In the case of the sliding window approach, onset delays were also properly mirrored in the measured plasticity, shown in Fig.~\ref{fig:window_plasticity}.

\subsection{Explained Variance}
\looseness=-1
\label{sec:variance}
To measure how strongly a grating drives a layer's activity, rather than whether it can be linearly decoded
from it, we regressed all units of the layer on the grating's orientation and scored the fit as $R^2$ on held-out stimuli and reported this as the fraction of the layer's total response variance this explains ($V$). Since orientation is $180^\circ$-periodic, we encode it as $(\sin 2\theta, \cos 2\theta)$: nearby orientations, including $0^\circ$ and $179^\circ$, stay close, and a linear fit can capture a unit tuned to any preferred orientation. A grating can otherwise be highly
linearly decodable while explaining little of the layer's variance. We summarize a receiving layer by the difference in variance share between its own input and the routed one,
$V(\theta_1) - V(\theta_0)$ (Fig.~\ref{fig:figure-b}), measured at the end of its plasticity window (whereas the magnitudes in Fig.~\ref{fig:figure-b} were at the onset of the windows). Positive values indicate
that the layer is dominated by its own input, negative values that it is captured by the routed
input. The balance contours in the heatmaps (Fig.~\ref{fig:figure-a}) mark where this difference is zero.

\end{document}